\documentclass{article}

\usepackage{microtype}
\usepackage{graphicx}
\usepackage{subcaption}
\usepackage{booktabs} % for professional tables

\usepackage{hyperref}

\usepackage[preprint]{icml2027}

\usepackage{amsmath}
\usepackage{amssymb}
\usepackage{mathtools}
\usepackage{amsthm}
\usepackage{array,placeins}

\usepackage[capitalize,noabbrev]{cleveref}

\theoremstyle{plain}

\theoremstyle{definition}

\theoremstyle{remark}

\usepackage[textsize=tiny]{todonotes}

\icmltitlerunning{CISMix: Channel-Independent Encoding and Support-Aware Channel Mixing for Irregular Time Series Forecasting}

\begin{document}

\twocolumn[
  \icmltitle{CISMix: Channel-Independent Encoding and Support-Aware Channel Mixing for Irregular Time Series Forecasting}

  % the [accepted] option to the icml2027 package.


  \icmlsetsymbol{equal}{*}

\begin{icmlauthorlist}
    \icmlauthor{Shusen Ma}{anon}
    \icmlauthor{Yingjie Shen}{anon}
    \icmlauthor{Haizhou Liang}{anon}
    \icmlauthor{Yun-Bo Zhao}{anon}
  \end{icmlauthorlist}
  \icmlaffiliation{anon}{University of Science and Technology of China}
  \icmlcorrespondingauthor{Yun-Bo Zhao}{ybzhao@ustc.edu.cn}

  \icmlkeywords{Machine Learning, ICML}

  \vskip 0.3in
]



\printAffiliationsAndNotice{}  % no special notice (required even if empty)

\begin{abstract}
In irregularly sampled multivariate time series, closely spaced measurements can reveal a variable's current level while leaving its rate of change uncertain. We propose Channel-Independent Encoding and Support-Aware Channel Mixing (CISMix), a forecasting model that uses observation times to decide what to share across variables. CISMix first encodes each variable independently and then refines its estimates using information from other variables. The trend branch fits local linear trends at multiple time scales. From the spacing and number of observations, it assesses how well each fit determines the current level and slope. A variable can thus share a reliable level estimate while drawing on other variables to refine its slope. The detail branch summarizes local fluctuations around learned time points and gives more weight to summaries from variables with more observations near those points. At each requested future time, CISMix combines the two branches' predictions using a weight learned for each variable. CISMix achieves the lowest reported mean squared error and mean absolute error among 14 methods on all four benchmarks.
\end{abstract}

\section{Introduction}
\label{sec:cismix_introduction}

In irregularly sampled multivariate time series, observation times and sampling frequencies vary across variables. In clinical monitoring, for instance, one variable may be recorded repeatedly during a period in which another is measured only once. A central problem in forecasting such series is determining \emph{when the history of a target variable is sufficient and when observations of related variables can improve its prediction}.

Channel-independent models forecast each variable separately using a shared temporal encoder~\citep{zeng2023linear,nie2023patchtst}. Channel mixing exploits dependencies across variables~\citep{liu2024itransformer}, with gains that depend on how reliably these dependencies can be estimated~\citep{han2024capacity}. Under irregular sampling, even a stable relationship can have different predictive value across forecast windows because the timing of observations affects how well each variable's dynamics can be estimated.

Existing approaches use timestamps to evolve latent states between observations~\citep{rubanova2019latent,schirmer2022cru}, interpolate features~\citep{shukla2021mtan}, or model interactions through observed events~\citep{yalavarthi2024grafiti,li2025hyperimts}. Combining the resulting representations requires specifying how each variable contributes to the forecast. For regularly sampled data, TimeXer encodes target and auxiliary variables at different resolutions~\citep{wang2024timexer}. In our setting, each variable can serve as both a source and a target within the same forecast window.

A variable may play different roles in estimating the level and slope of a local trend. Measurements concentrated near the forecast boundary may establish a variable's current level while leaving its slope uncertain. The same number of measurements spread over a longer interval may yield identical fitted coefficients but constrain the slope more precisely. In the first case, a related variable could help refine the slope while preserving the level. This distinction is lost if the mixing layer receives only the fitted coefficients.

To preserve this distinction, we propose Channel-Independent Encoding and Support-Aware Channel Mixing (\textbf{CISMix}). The model retains each estimate's \emph{temporal support}, which measures how strongly the observation times constrain its individual components. The \emph{trend branch} fits local linear models to each variable at multiple time scales. Each fit quantifies support for different combinations of level and slope. CISMix emphasises well-supported combinations in outgoing messages and directs incoming corrections toward less constrained combinations.
Because linear trends can obscure short-lived fluctuations, a parallel \emph{detail branch} summarises observations around learned time points. It gives greater weight to summaries from variables with higher observation coverage around these points. At each requested future time, CISMix combines the two forecasts using a weight learned for each variable.

In summary, our contributions are as follows:
\begin{enumerate}
\item We propose a general framework named Channel-Independent Encoding and Support-Aware Channel Mixing (\textbf{CISMix}). This framework trains the channelwise encoders, cross-channel exchanges, and forecast readouts jointly in both the Trend Branch and the Detail Branch.
\item We introduce complementary sender and receiver operators in Trend Exchange. The sender emphasises well-supported directions, and the receiver admits corrections along weakly constrained ones. Detail Exchange weights local summaries by coverage. Both exchanges use compact factorised message pools.
\item Experiments on four benchmarks show that CISMix achieves the lowest reported mean squared error (MSE) and mean absolute error (MAE) among fourteen methods. It also has the lowest mean additional inference memory among five profiled models. 
\end{enumerate}

\section{Related Work}
\label{sec:cismix_related-work}
\paragraph{How channels interact.}
The Patch Time Series Transformer (PatchTST) shares weights across channels while attending to patches within each series~\citep{nie2023patchtst}. The inverted Transformer (iTransformer) instead attends across tokens representing entire variables~\citep{liu2024itransformer}. TimeXer couples patch-level temporal modelling with attention to auxiliary variables~\citep{wang2024timexer}. CISMix uses two stages within each branch. The first encodes a channel on its own time axis. The second updates the encoding according to the observation times behind each estimate.

\paragraph{Learning from asynchronous observations.}
Set Functions for Time Series (SeFT) aggregate timestamped observations~\citep{horn2020seft}. Multi-Time Attention Networks (mTAN) learn how to weight observations at reference times~\citep{shukla2021mtan}. Continuous Recurrent Units (CRU) propagate a latent state between measurements~\citep{schirmer2022cru}. Graphs for Forecasting Irregularly Sampled Time Series (GraFITi) represent observations as edges between timestamps and variables~\citep{yalavarthi2024grafiti}. The hypergraph neural network for irregular multivariate time series forecasting (HyperIMTS) groups observations by timestamp and variable~\citep{li2025hyperimts}.

\paragraph{Temporal compression before forecasting.}
APN aggregates observations into adaptive patches independently for each variable~\citep{liu2026apn}. Transformable Patching Graph Neural Networks (tPatchGNN) exchange information across patched series~\citep{zhang2024tpatchgnn}. KAFNet combines convolutional smoothing and temporal kernel aggregation with frequency-domain attention~\citep{zhou2026kafnet}. CISMix retains the geometry of each local fit after compression, so two similar estimates can carry different weights in a cross-channel update.

\section{Method}
\label{sec:cismix_method}

\subsection{Problem Formulation and Overview}
\label{sec:cismix_overview}

Let $X\in\mathbb R^{T\times C}$ contain $C$ channels at the $T$ distinct observation times $t_i\in[t_s,t_0]$. The mask $M$ has $m_{ic}=1$ if channel $c$ was observed at $t_i$ and zero otherwise. Given $Q$ future times $t_j^q$, we predict $\widehat Y\in\mathbb R^{Q\times C}$ and score only observed targets~\citep{li2025hyperimts}. We measure time from the forecast boundary $t_0$ in units of the history length $\Delta=\max(t_0-t_s,10^{-6})$.
\begin{equation}
\tau_i=\frac{t_i-t_0}{\Delta},\qquad q_j=\frac{t_j^q-t_0}{\Delta}.
\label{eq:cismix_time}
\end{equation}
The boundary is now at zero. All kernels use the same history interval $[-1,0]$, and $q=q_j$ measures a forecast horizon in units of that interval. Superscripts $T$ and $D$ denote trend and detail, $\top$ denotes transpose, and $\sigma$ is the sigmoid function.

\begin{figure*}[t]
\centering
\includegraphics[width=0.95\textwidth]{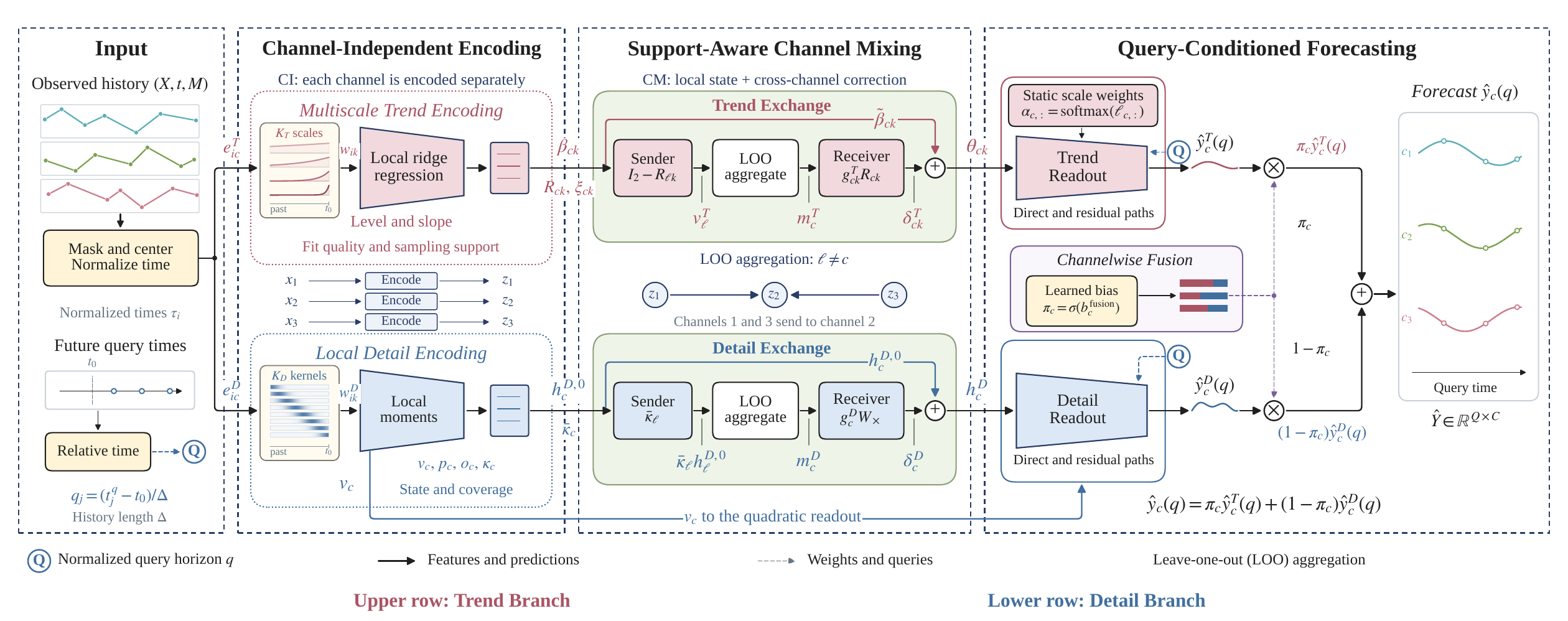}
\caption[CISMix framework]{\textbf{CISMix architecture.} The centre diagrams illustrate channel independence (CI) and channel mixing (CM). Each $z_c$ represents one channel's encoding. Leave-one-out (LOO) aggregation pools senders $\ell\ne c$. Colored paths carry the receiver's own estimates. The lower blue path feeds $v_c$ directly to the Detail Readout. Circled Q denotes the shared horizon $q$.}
\label{fig:cismix_architecture}
\end{figure*}

Figure~\ref{fig:cismix_architecture} traces two paths from history to forecast. The Trend Branch fits a level and slope at each scale. The Detail Branch summarises local fluctuations. Both start with a channel's own observations, add a correction from other channels, and evaluate the updated state at the same horizon $q$.
   
\subsection{Channel-Independent Encoding}
\label{sec:cismix_ci}
Each branch $b\in\{T,D\}$ learns an anchor $a_c^b$. Multiscale Trend Encoding takes the deviations $e_{ic}^T$ as input, and Local Detail Encoding takes $e_{ic}^D$:
\begin{equation}
a_c^b=\bar x_c+\sigma(\gamma_c^b)
(x_c^{\mathrm{last}}-\bar x_c),\quad
e_{ic}^b=m_{ic}(x_{ic}-a_c^b),
\label{eq:cismix_anchor}
\end{equation}
The learned $\sigma(\gamma_c^b)$ interpolates between the observed mean $\bar x_c$ and last reading $x_c^{\mathrm{last}}$. The mask zeros missing entries. Each readout restores its anchor after modelling changes around it.

\paragraph{Multiscale Trend Encoding.}
We fit a line at the forecast boundary at each of $K_T$ scales. A learned rate $\lambda_k>0$ sets the decay of the observation weights and the time scale of the linear basis:
\begin{equation}
w_{ik}=\exp(\lambda_k\tau_i),\qquad
\phi_{ik}=[1,(1+\lambda_k)\tau_i]^\top.
\end{equation}
Larger $\lambda_k$ concentrates the fit near $t_0$. The weighted Gram matrix $G_{ck}$ depends only on the sampling times and mask for a given rate. The vector $b_{ck}$ pairs the same basis with the observed deviations. We compute
\begin{equation}
\begin{aligned}
G_{ck}&=\sum_i m_{ic}w_{ik}\phi_{ik}\phi_{ik}^{\top},\\
b_{ck}&=\sum_i w_{ik}e_{ic}^T\phi_{ik},\\
\beta_{ck}&=(G_{ck}+\eta_{ck}I_2)^{-1}b_{ck},\\
R_{ck}&=\eta_{ck}(G_{ck}+\eta_{ck}I_2)^{-1},
\end{aligned}
\label{eq:cismix_fit}
\end{equation}
where $I_2$ is the identity and $\eta_{ck}>0$ is a learned ridge penalty~\citep{hoerl1970ridge}. The coefficients $\beta_{ck,0}$ and $\beta_{ck,1}$ estimate the level relative to $a_c^T$ at $t_0$ and the slope in scaled time $(1+\lambda_k)\tau$, respectively.

The same inverse yields $R_{ck}$. Along a direction of $G_{ck}$ with eigenvalue $g$, the weight $\eta_{ck}/(g+\eta_{ck})$ measures how weakly the observations constrain the fit (Appendix~\ref{app:operators}). A single reading at $t_0$ gives $G_{ck}=\operatorname{diag}(1,0)$, constraining the level but leaving the slope open to correction. Trend Exchange receives $\beta_{ck}$, $R_{ck}$, and a descriptor $\xi_{ck}$ containing fit error, effective sample size, time spread, and both diagonal entries of $R_{ck}$ (Appendix~\ref{app:cismix_details}).

\paragraph{Local Detail Encoding.}
To capture fluctuations that a line can smooth away, we place $K_D$ Gaussian kernels at learned centres $\mu_k$ with widths $s_k>0$:
\begin{equation}
z_{ik}=\frac{\tau_i-\mu_k}{s_k},\quad
w^D_{ik}=e^{-z_{ik}^2/2},\quad
A_{ck}=\sum_i m_{ic}w^D_{ik}.
\end{equation}
The standardised offset $z_{ik}$ locates a reading within a kernel, and $A_{ck}$ measures the observation mass there. We use $D_{ck}=A_{ck}+10^{-3}$ to stabilize sparse windows and $\widetilde z_{ik}=\operatorname{clip}(z_{ik},-8,8)$ to bound the offsets in the moments:
\begin{equation}
\begin{aligned}
v_{ck}&=\frac{\sum_i w^D_{ik}e_{ic}^D}{D_{ck}},&
o_{ck}&=\frac{\sum_i m_{ic}w^D_{ik}\widetilde z_{ik}}{D_{ck}},\\
p_{ck}&=\frac{\sum_i w^D_{ik}e_{ic}^D\widetilde z_{ik}}{D_{ck}}
-v_{ck}o_{ck},&
\kappa_{ck}&=\frac{A_{ck}}{A_{ck}+1}.
\end{aligned}
\label{eq:cismix_detail}
\end{equation}
The weighted means $v_{ck}$ and $o_{ck}$ summarise values and offsets. Their stabilised covariance $p_{ck}$ is positive when later readings tend to be higher. Coverage $\kappa_{ck}$ distinguishes an empty kernel from readings near the anchor. We stack these features across kernels, concatenate channel metadata $\zeta_c^D$, and project to width $h$:
\begin{equation}
h_c^{D,0}=\operatorname{SiLU}\!\left(
W_D[v_c;p_c;o_c;\kappa_c;\zeta_c^D]+b_D+b_c^D
\right)\in\mathbb R^h.
\label{eq:cismix_detail_hidden}
\end{equation}
A shared projection $(W_D,b_D)$ and channel bias $b_c^D$ precede a sigmoid-weighted linear unit (SiLU)~\citep{elfwing2018silu}. The metadata describe the anchor, last value, mean, observation age, and count (Appendix~\ref{app:cismix_details}). Detail Exchange receives $h_c^{D,0}$ and mean coverage $\bar\kappa_c$. The readout also receives $v_c$ directly.

\subsection{Support-Aware Channel Mixing}
\label{sec:cismix_cm}
In Figure~\ref{fig:cismix_architecture}, channel 2 keeps its own estimate while channels 1 and 3 supply a correction. More generally, LOO aggregation pools senders $\ell\ne c$ for receiver $c$. Both exchanges use factors of width $r$.

\paragraph{Trend Exchange.}
Sender $\ell$ restores its absolute level and applies $I_2-R_{\ell k}$ to emphasize well-supported directions:
\begin{equation}
\bar\beta_{\ell k}=\beta_{\ell k}+[a_\ell^T,0]^\top,\quad
s_{\ell k}=(I_2-R_{\ell k})\bar\beta_{\ell k}.
\end{equation}
The matrices $S_{\ell k}\in\mathbb R^{2\times r}$ project each scale into a common space. Summing over scales gives the outgoing vector $v_\ell^T$. LOO aggregation then forms the message $m_c^T\in\mathbb R^r$:
\begin{equation}
v_\ell^T=\sum_k S_{\ell k}^{\top}s_{\ell k},\qquad
m_c^T=\frac{\sum_{\ell\ne c}v_\ell^T}{\sqrt{\max(1,C-1)}}.
\label{eq:cismix_trend_message}
\end{equation}
A shared bias-free network $\psi$ with a SiLU hidden layer of width $4r$ transforms $m_c^T$. The receiver $U_{ck}\in\mathbb R^{2\times r}$ projects it into a level and a slope for scale $k$:
\begin{equation}
\begin{aligned}
g_{ck}^T&=\sigma(\omega_{ck}+w_\xi^\top\xi_{ck}),\\
\delta_{ck}^T&=g_{ck}^T R_{ck}U_{ck}\psi(m_c^T),\\
\tilde\beta_{ck}&=\operatorname{diag}(1,2\tanh\upsilon_{ck})\beta_{ck},\\
\theta_{ck}&=\tilde\beta_{ck}+\delta_{ck}^T.
\end{aligned}
\label{eq:cismix_trend_exchange}
\end{equation}
The red path carries $\tilde\beta_{ck}$, which preserves the local level and rescales the slope by $2\tanh\upsilon_{ck}$. The gate $g_{ck}^T$ uses $\xi_{ck}$ and a learned bias $\omega_{ck}$ to set the correction strength. The matrix $R_{ck}$ favours weakly supported directions. Adding $\delta_{ck}^T$ yields the coefficients $\theta_{ck}$ for the Trend Readout. Thus a channel observed only at $t_0$ can receive a slope correction without sending slope information.

\paragraph{Detail Exchange.}
Sender $\ell$ scales $h_\ell^{D,0}$ by its mean coverage $\bar\kappa_\ell=K_D^{-1}\sum_k\kappa_{\ell k}$. The inner product of learned factors $u_c^D,s_\ell^D\in\mathbb R^r$ weights each sender in the LOO sum:
\begin{equation}
\begin{aligned}
m_c^D&=\sum_{\ell\ne c}
\langle u_c^D,s_\ell^D\rangle\,\bar\kappa_\ell h_\ell^{D,0},\\
\delta_c^D&=g_c^D W_\times m_c^D,\qquad h_c^D=h_c^{D,0}+\delta_c^D.
\end{aligned}
\label{eq:cismix_detail_exchange}
\end{equation}
The receiver maps the pooled message $m_c^D\in\mathbb R^h$ through $W_\times$ and gates it using its own history. Adding $\delta_c^D$ to the local state $h_c^{D,0}$ gives the mixed state $h_c^D$.
\begin{equation}
\begin{aligned}
g_c^D&=\sigma\!\left(
w_g^\top[\mathrm{age}_c,\bar\kappa_c,\log(1+E_c)]^\top+b_g
\right),\\
E_c&=\frac{\sum_i(e_{ic}^D)^2}{\max(n_c,1)}.
\end{aligned}
\end{equation}
Here $\mathrm{age}_c$ is the normalized time since the last reading, and $E_c$ measures variation around the anchor over $n_c$ observations. An empty channel has $I_2-R_{ck}=0$ and $\bar\kappa_c=0$. It sends nothing but can receive both corrections.

\subsection{Query-Conditioned Forecasting}
\label{sec:cismix_readout}
The readouts evaluate $\theta_{ck}$ and $h_c^D$ at the same $q$. Encoding and exchange run once per history, regardless of the number of queries.

\begin{table*}[t]
\centering
\caption{Test errors reported as mean $\pm$ standard deviation. Bold and underline mark the two lowest means in order. CISMix uses five seeds (2024--2028). $^\dagger$ denotes the repaired PhysioNet \cite{ma2026ctlite}. }
\label{tab:cismix_accuracy}
\setlength{\tabcolsep}{2pt}
\renewcommand{\arraystretch}{1.12}
\resizebox{\textwidth}{!}{%
\begin{tabular}{lcccccccc}
\toprule
& \multicolumn{2}{c}{HumanActivity} & \multicolumn{2}{c}{USHCN} & \multicolumn{2}{c}{PhysioNet$^\dagger$} & \multicolumn{2}{c}{MIMIC-III}\\
\cmidrule(lr){2-3}\cmidrule(lr){4-5}\cmidrule(lr){6-7}\cmidrule(lr){8-9}
Method & MSE & MAE & MSE & MAE & MSE & MAE & MSE & MAE\\
\midrule
PrimeNet & $4.2507\!\pm\!0.0041$ & $1.7018\!\pm\!0.0011$ & $0.4930\!\pm\!0.0015$ & $0.4954\!\pm\!0.0018$ & $0.8128\!\pm\!0.00004$ & $0.6977\!\pm\!0.00006$ & $0.9073\!\pm\!0.0001$ & $0.6614\!\pm\!0.0001$\\
NeuralFlows & $0.1722\!\pm\!0.0090$ & $0.3150\!\pm\!0.0094$ & $0.2087\!\pm\!0.0258$ & $0.3157\!\pm\!0.0187$ & $0.3910\!\pm\!0.00303$ & $0.4360\!\pm\!0.00201$ & $0.6085\!\pm\!0.0101$ & $0.5306\!\pm\!0.0066$\\
CRU & $0.1387\!\pm\!0.0073$ & $0.2607\!\pm\!0.0092$ & $0.2168\!\pm\!0.0162$ & $0.3180\!\pm\!0.0248$ & $0.5917\!\pm\!0.00340$ & $0.5604\!\pm\!0.00199$ & $0.5895\!\pm\!0.0092$ & $0.5151\!\pm\!0.0048$\\
mTAN & $0.0993\!\pm\!0.0026$ & $0.2219\!\pm\!0.0047$ & $0.5561\!\pm\!0.2020$ & $0.5015\!\pm\!0.0968$ & $0.3711\!\pm\!0.00459$ & $0.4231\!\pm\!0.00356$ & $0.9408\!\pm\!0.1126$ & $0.6755\!\pm\!0.0459$\\
SeFT & $1.3786\!\pm\!0.0024$ & $0.9762\!\pm\!0.0007$ & $0.3345\!\pm\!0.0022$ & $0.4083\!\pm\!0.0084$ & $0.7912\!\pm\!0.00223$ & $0.6860\!\pm\!0.00079$ & $0.9230\!\pm\!0.0015$ & $0.6628\!\pm\!0.0008$\\
GNeuralFlow & $0.3936\!\pm\!0.1585$ & $0.4541\!\pm\!0.0841$ & $0.2205\!\pm\!0.0421$ & $0.3286\!\pm\!0.0412$ & $0.8433\!\pm\!0.15458$ & $0.6791\!\pm\!0.06523$ & $0.8957\!\pm\!0.0209$ & $0.6450\!\pm\!0.0072$\\
GRU-D & $0.1893\!\pm\!0.0627$ & $0.3253\!\pm\!0.0485$ & $0.2097\!\pm\!0.0493$ & $0.3045\!\pm\!0.0305$ & $0.3270\!\pm\!0.00157$ & $0.3917\!\pm\!0.00091$ & $0.4759\!\pm\!0.0100$ & $0.4526\!\pm\!0.0055$\\
Raindrop & $0.0916\!\pm\!0.0072$ & $0.2114\!\pm\!0.0072$ & $0.2035\!\pm\!0.0336$ & $0.3029\!\pm\!0.0264$ & $0.3330\!\pm\!0.00157$ & $0.3965\!\pm\!0.00138$ & $0.6754\!\pm\!0.1829$ & $0.5444\!\pm\!0.0868$\\
Warpformer & $0.0449\!\pm\!0.0010$ & $0.1228\!\pm\!0.0018$ & $0.1888\!\pm\!0.0598$ & $0.2939\!\pm\!0.0591$ & $0.2888\!\pm\!0.00141$ & $0.3556\!\pm\!0.00095$ & $0.4302\!\pm\!0.0035$ & $0.4025\!\pm\!0.0014$\\
tPatchGNN & $0.0443\!\pm\!0.0009$ & $0.1247\!\pm\!0.0031$ & $0.1885\!\pm\!0.0403$ & $0.3084\!\pm\!0.0479$ & $0.2923\!\pm\!0.00291$ & $0.3595\!\pm\!0.00321$ & $0.4431\!\pm\!0.0115$ & $0.4077\!\pm\!0.0088$\\
GraFITi & $0.0437\!\pm\!0.0005$ & $0.1221\!\pm\!0.0017$ & $0.1691\!\pm\!0.0093$ & $0.2777\!\pm\!0.0248$ & $\underline{0.2873}\!\pm\!0.00213$ & $\underline{0.3531}\!\pm\!0.00214$ & $0.4359\!\pm\!0.0455$ & $0.4142\!\pm\!0.0297$\\
APN & $0.0421\!\pm\!0.0001$ & $0.1159\!\pm\!0.0006$ & $\underline{0.1590}\!\pm\!0.0137$ & $\underline{0.2611}\!\pm\!0.0167$ & $0.2947\!\pm\!0.00310$ & $0.3610\!\pm\!0.00610$ & $\underline{0.4292}\!\pm\!0.0027$ & $\underline{0.4016}\!\pm\!0.0016$\\
KAFNet & $\underline{0.0418}\!\pm\!0.0002$ & $\underline{0.1140}\!\pm\!0.0007$ & $0.1916\!\pm\!0.0191$ & $0.2909\!\pm\!0.0338$ & $0.2963\!\pm\!0.0017$ & $0.3630\!\pm\!0.0043$ & $0.4472\!\pm\!0.0302$ & $0.4052\!\pm\!0.0211$\\
\midrule
\textbf{CISMix} & $\mathbf{0.0413}\!\pm\!0.0005$ & $\mathbf{0.1124}\!\pm\!0.0004$ & $\mathbf{0.1523}\!\pm\!0.0026$ & $\mathbf{0.2454}\!\pm\!0.0026$ & $\mathbf{0.2832}\!\pm\!0.0005$ & $\mathbf{0.3424}\!\pm\!0.0007$ & $\mathbf{0.3838}\!\pm\!0.0030$ & $\mathbf{0.3629}\!\pm\!0.0009$\\
\bottomrule
\end{tabular}}
\end{table*}

\paragraph{Trend Readout.}
We extrapolate the corrected slope in the same units as the fit. With $q_+=\max(q,0)$, its effective horizon is
\begin{equation}
d_{ck}(q)=q(1+\lambda_k)
\exp\!\left[-\operatorname{softplus}(\nu_{ck})\lambda_k q_+\right].
\end{equation}
The learned $\nu_{ck}$ controls the decay. At $q=0$, the slope term vanishes, leaving each scale's corrected level.
\begin{equation}
\begin{aligned}
\widehat y_c^T(q)&=a_c^T+b_c^{\mathrm{out}}
\\ &\quad +\sum_k\alpha_{ck}\big[\theta_{ck,0}
+d_{ck}(q)\theta_{ck,1}\big]
+f_c^T(q),\\
\alpha_{c:}&=\operatorname{softmax}(\ell_{c:}).
\end{aligned}
\label{eq:cismix_trend_readout}
\end{equation}
Learned logits $\ell_{c:}$ yield weights $\alpha_{ck}$ that average scale forecasts, and $b_c^{\mathrm{out}}$ shifts the result. The residual $f_c^T(q)$ uses a width-$h$ SiLU layer to combine the individual scale forecasts, fit descriptors, channel metadata, and query features (Appendix~\ref{app:readout}).

\paragraph{Detail Readout.}
The lower blue path in Figure~\ref{fig:cismix_architecture} carries $v_c$ directly into a quadratic forecast. Other channels can affect this branch only through the nonlinear residual computed from $h_c^D$.
\begin{equation}
\begin{aligned}
p_c^{\mathrm{out}}&=\sum_k v_{ck}L_{ck}\in\mathbb R^3,\\
\varphi_D(q)&=[q,q^2,\log(1+q_+),\sin(\pi q),\cos(\pi q)-1]^\top,\\
z_c^D(q)&=\operatorname{SiLU}(h_c^D+U_D\varphi_D(q)),\\
\widehat y_c^D(q)&=a_c^D+
(p_c^{\mathrm{out}})^\top[1,q,q^2]^\top
\\ &\quad +(w_D+w_{D,c})^\top z_c^D(q).
\end{aligned}
\label{eq:cismix_detail_readout}
\end{equation}
The learned vectors $L_{ck}$ map $v_c$ to three polynomial coefficients. The projection $U_D\varphi_D(q)$ conditions $h_c^D$ on the query. Shared and channel-specific vectors $w_D,w_{D,c}$ read out the residual.

\paragraph{Channelwise Fusion.}
For each query, a learned weight $\pi_c$ combines the trend and detail forecasts for channel $c$.
\begin{equation}
\widehat y_c(q)=\pi_c\widehat y_c^T(q)
+(1-\pi_c)\widehat y_c^D(q),\qquad
\pi_c=\sigma(b_c^{\mathrm{fusion}}).
\label{eq:cismix_fusion}
\end{equation}
The trend weight $\pi_c$ and scale weights $\alpha_{ck}$ are fixed across histories and horizons after training. The exchange gates adapt to each history.

\subsection{Learning Objective and Computational Cost}
For sample $b$, query $j$, and channel $c$, let $\epsilon_{bjc}=\widehat y_{bjc}-y_{bjc}$. We average the loss over observed targets $\Omega_y$ in the batch:
\begin{equation}
\mathcal L=
\frac{1}{|\Omega_y|}
\sum_{(b,j,c)\in\Omega_y}
\left[
\epsilon_{bjc}^2
+\lambda_{\mathrm{MAE}}|\epsilon_{bjc}|
\right].
\label{eq:cismix_loss}
\end{equation}
The weight $\lambda_{\mathrm{MAE}}$ balances MAE against MSE. We skip batches with no targets (Appendix~\ref{app:cismix_experiments}).

For a batch of size $B$, the implemented dense masked computation has time complexity
\begin{equation}
\begin{split}
O\!\Big(B\big[
&TC(K_T+K_D)\\
&+C(K_Tr+r^2+K_Dh+rh+h^2)\\
&+QC(K_Th+h)\big]\Big).
\end{split}
\label{eq:cismix_cost}
\end{equation}
The three terms cover temporal summaries, encoding and exchange, and query readout. With fixed widths and scale counts, cost grows linearly in each of $T$, $C$, and $Q$. Parameter counts are independent of history and forecast lengths (Appendix~\ref{app:cismix_details}).

\section{Experiments}
\label{sec:cismix_experiments}
%We compare forecast errors and computational costs, then examine when cross-channel exchange helps individual targets.

\begin{table*}[!t]
\centering
\caption{Component removal with the dataset-specific settings
and five seeds from Table~\ref{tab:cismix_accuracy}.
Full CISMix reuses the original checkpoints.
Entries show test means $\pm$ sample standard deviations.
$\underline{\textit{Underlined italics}}$ indicate that the corresponding variant outperforms the full CISMix model.}
\label{tab:cismix_removal}
\setlength{\tabcolsep}{2pt}
\resizebox{\textwidth}{!}{%
\begin{tabular}{@{}lcccccccc@{}}
\toprule
& \multicolumn{2}{c}{HumanActivity}
& \multicolumn{2}{c}{USHCN}
& \multicolumn{2}{c}{PhysioNet}
& \multicolumn{2}{c}{MIMIC-III}\\
\cmidrule(lr){2-3}
\cmidrule(lr){4-5}
\cmidrule(lr){6-7}
\cmidrule(lr){8-9}
Variant
& MSE & MAE
& MSE & MAE
& MSE & MAE
& MSE & MAE\\
\midrule

Full CISMix
& $0.0413\!\pm\!0.0005$
& $0.1124\!\pm\!0.0004$
& $0.1523\!\pm\!0.0026$
& $0.2454\!\pm\!0.0026$
& $0.2832\!\pm\!0.0005$
& $0.3424\!\pm\!0.0007$
& $0.3838\!\pm\!0.0030$
& $0.3629\!\pm\!0.0009$\\

No exchange
& $0.0420\!\pm\!0.0013$
& $0.1126\!\pm\!0.0011$
& $0.1524\!\pm\!0.0024$
& $\underline{\textit{0.2377}}\!\pm\!0.0014$
& $0.2836\!\pm\!0.0002$
& $\underline{\textit{0.3420}}\!\pm\!0.0005$
& $0.4055\!\pm\!0.0014$
& $0.3714\!\pm\!0.0003$\\

No Trend Branch
& $0.0418\!\pm\!0.0009$
& $0.1126\!\pm\!0.0002$
& $0.1670\!\pm\!0.0058$
& $0.2572\!\pm\!0.0046$
& $\underline{\textit{0.2824}}\!\pm\!0.0008$
& $\underline{\textit{0.3419}}\!\pm\!0.0004$
& $0.3902\!\pm\!0.0043$
& $0.3657\!\pm\!0.0013$\\

No Detail Branch
& $0.0425\!\pm\!0.0008$
& $0.1129\!\pm\!0.0007$
& $\underline{\textit{0.1483}}\!\pm\!0.0013$
& $0.2479\!\pm\!0.0019$
& $0.2841\!\pm\!0.0008$
& $0.3425\!\pm\!0.0007$
& $0.3867\!\pm\!0.0016$
& $0.3635\!\pm\!0.0006$\\

\bottomrule
\end{tabular}}
\end{table*}

\begin{figure*}[!t]
\centering
\includegraphics[width=0.9\textwidth]{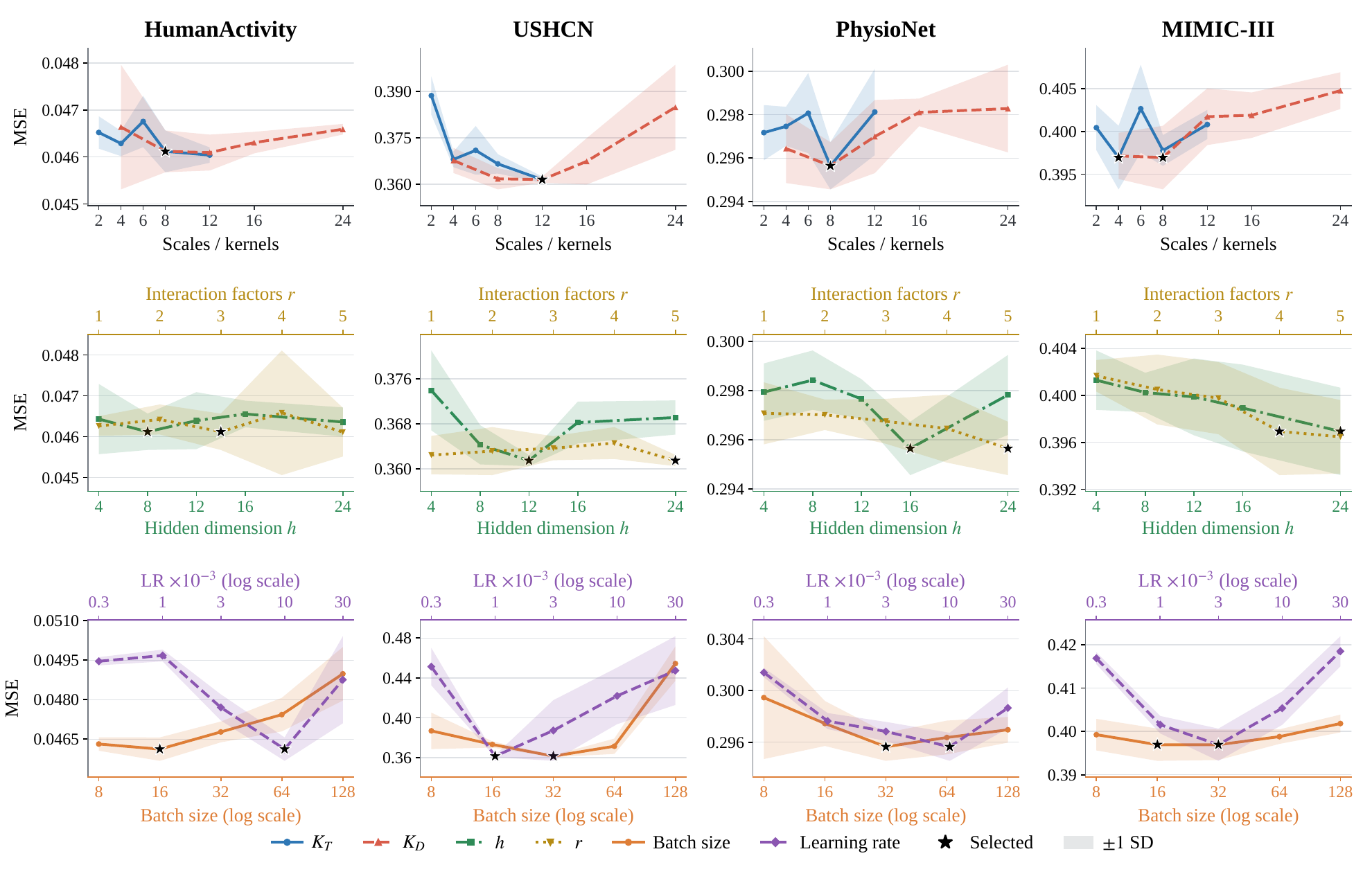}
\caption{Validation MSE over five training seeds. Bands show one sample standard deviation (SD). The stars mark the configurations used in Table~\ref{tab:cismix_accuracy}. Rows vary trend scales and detail kernels, hidden width and interaction dimension, and batch size and learning rate (LR), respectively.}
\label{fig:cismix_sensitivity}
\end{figure*}

\subsection{Experimental Setup}
Our benchmarks cover motion tracking (Localisation Data for Person Activity, or HumanActivity), weather (United States Historical Climatology Network, USHCN), and intensive care (the 2012 PhysioNet Challenge and Medical Information Mart for Intensive Care III, MIMIC-III). Appendix~\ref{app:cismix_data} gives forecasting windows and split sizes. We also validated our model on a carotid plaque dataset provided by a local hospital (Appendix~\ref{app:carotid}). 

We train CISMix with adaptive moment estimation (Adam)~\citep{kingma2015adam} for at most 200 epochs, using a patience of ten epochs on validation MSE. The MAE weight in Eq.~\ref{eq:cismix_loss} is 1 for HumanActivity and 0.5 elsewhere. Each observed target has equal weight. We report means and sample standard deviations over seeds 2024--2028. Appendix~\ref{app:cismix_experiments} describes checkpoint selection and Tables~\ref{tab:cismix_config}--\ref{tab:cismix_initialization} give the settings.

\paragraph{Baselines.}
In addition to the forecasters in Section~\ref{sec:cismix_related-work}, we also include PrimeNet for irregular-series pretraining~\citep{chowdhury2023primenet}, Neural Flows~\citep{bilos2021neuralflows}, Graph Neural Flows (GNeuralFlow)~\citep{mercatali2024gneuralflow}, a gated recurrent unit with trainable decays (GRU-D)~\citep{che2018grud}, the sensor graph model Raindrop~\citep{zhang2022raindrop}, and the multiscale Warpformer~\citep{zhang2023warpformer}.

\subsection{Forecasting Performance}
CISMix has the lowest reported mean error in each column of Table~\ref{tab:cismix_accuracy}. The largest reduction relative to APN occurs on MIMIC-III, where MSE falls by 10.58\% and MAE by 9.64\%. On USHCN, the reductions are 4.20\% and 6.03\%, respectively. KAFNet is closest on HumanActivity (MSE 0.0418 versus 0.0413 for CISMix), and GraFITi is closest on PhysioNet (0.2873 versus 0.2832).

The size of the improvement varies considerably even where the ranking is the same. On HumanActivity, the difference in MAE between KAFNet and CISMix is 0.0016. On MIMIC-III, the gap to the next closest method is 0.0387. To understand which part of the model accounts for these differences, we first remove components and retrain. We then study the dependence of individual forecasts on cross-channel inputs using the fitted models.

\subsection{Component Removal}
%Table~\ref{tab:cismix_removal} compares variants at the same reference dimensions. Removing a branch leaves one readout and eliminates Channelwise Fusion. Removing both exchanges preserves the local paths in Figure~\ref{fig:cismix_architecture}, including the direct input $v_c$, and retains fusion. Appendix~\ref{app:removal} details the training protocol.

%Cross-channel information contributes most on MIMIC-III. Removing both exchanges raises its MSE by 5.35\%, compared with 2.67\% on HumanActivity, 0.02\% on USHCN, and 0.19\% on PhysioNet. USHCN benefits chiefly from the Trend Branch itself, and removing it increases MSE by 9.94\%. 

%On HumanActivity, removing the Detail Branch raises MSE from 0.0414 to 0.0425, the same rounded error as removing both exchanges. On MIMIC-III, either branch alone outperforms the variant that retains both encoders but prevents communication between channels. 

Table~\ref{tab:cismix_removal} examines the contribution of channel mixing and the two temporal branches. For each dataset, we adopt the hyperparameter configuration used in Table~\ref{tab:cismix_accuracy} and retrain each ablated variant from scratch. Removing both exchanges preserves the two channel-independent paths and Channelwise Fusion. Removing either branch leaves the other branch, including its exchange and readout, to produce the final forecast. Appendix~\ref{app:removal} provides further details.

The contribution of channel mixing is most pronounced on MIMIC-III, where removing both exchanges increases MSE by 5.66\% and MAE by 2.34\%. Interestingly, either branch alone outperforms the two-branch variant without exchange. This suggests that the ability to exploit information from other channels is particularly important for forecasting sparsely observed variables.

The relative importance of the two branches varies across datasets. On HumanActivity, removing the Detail Branch leads to the largest increase in MSE (3.00\%), and all three removals increase MSE across all five seeds. On USHCN, removing the Trend Branch increases MSE by 9.63\%, while the Trend Branch alone achieves the lowest MSE and the variant without exchange achieves the lowest MAE. On PhysioNet, the Detail Branch alone slightly improves upon Full CISMix, reducing MSE and MAE by 0.26\% and 0.13\%, respectively. These results highlight the different contributions of temporal representations and cross-channel information across datasets.

\subsection{Computational Efficiency}
\begin{table}[!t]
\centering\small\setlength{\tabcolsep}{3pt}
\caption{Mean computational cost over four datasets. Training and inference times are in milliseconds per batch of four. We report millions of floating-point operations (MFLOPs) in matrix products and convolutions, and additional peak inference memory in mebibytes (MiB).}
\label{tab:profile_summary}
\begin{tabular}{lrrrr}\toprule
Model & MFLOPs & Train & Infer & Memory\\\midrule
CISMix & 3.34 & 7.78 & 2.13 & \textbf{1.35}\\
APN & 142.31 & \textbf{2.48} & \textbf{0.68} & 15.76\\
KAFNet & \textbf{3.21} & 4.16 & 1.02 & 2.00\\
tPatchGNN & 1,149.96 & 4.19 & 1.26 & 130.51\\
Warpformer & 15,837.23 & 32.88 & 16.38 & 121.17\\\bottomrule
\end{tabular}
\end{table}
The four models contain 3,617 to 21,685 parameters, independent of history length and forecast horizon (Table~\ref{tab:cismix_config}). We profile five methods on the same device and batches (Appendix~\ref{app:radar}).

CISMix requires 1.16--1.56 MiB of additional inference memory across the four datasets (Table~\ref{tab:profile_summary}). Its largest absolute saving relative to APN occurs on HumanActivity (1.31 versus 27.60 MiB). On MIMIC-III, CISMix has more parameters than APN (21,685 versus 13,777) yet requires 1.56 versus 24.25 MiB of additional memory per inference batch. Learned weights persist across batches, whereas temporary storage also depends on the intermediate representations.

APN has the shortest training and inference times. KAFNet uses slightly fewer profiled operations than CISMix and takes 1.02 milliseconds (ms) per inference batch, compared with 2.13 ms for CISMix. Elementwise operations and reductions also contribute to latency. Table~\ref{tab:effraw} breaks down the measurements by dataset.

\begin{figure}[t]
\centering
\includegraphics[width=.9\columnwidth]{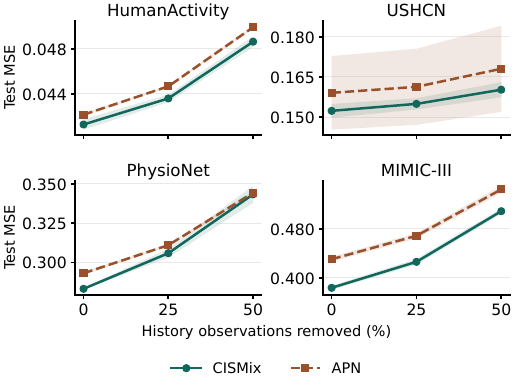}
\caption{Test MSE under random observation loss. Both models see identical masks and targets. Curves average five seeds and bands show one sample standard deviation. We average three masks per seed at each nonzero removal rate.}
\label{fig:thin}
\end{figure}

\subsection{Conditional Hyperparameter Sensitivity}
Table~\ref{tab:cismix_grid} lists the five candidate values for each coordinate. Figure~\ref{fig:cismix_sensitivity} varies one of six hyperparameters while fixing the other five at their selected values. The curves show validation MSE averaged over five seeds at each point.

On USHCN and PhysioNet, the selected settings attain the lowest mean validation MSE on each of the six conditional grids. On HumanActivity, increasing $K_T$ or $K_D$ to 12, or $r$ to 5, lowers validation MSE. MIMIC-III also has lower means at $r=5$ and at a training batch size of 32. Although some selected hyperparameters do not coincide with the minima of their respective sensitivity curves, the relative differences in validation MSE remain below 0.18\% across all such cases. On HumanActivity and MIMIC-III, the smaller architectural configurations reduce parameter counts and computational costs with negligible loss in validation accuracy. The smaller training batch size on MIMIC-III also reduces memory requirements. These results suggest that CISMix offers a favourable trade-off between forecasting accuracy and computational efficiency.

\subsection{Observation Support at Test Time}
\label{sec:supporttests}

\paragraph{Forecasting after moderate observation loss.}
We removed 25\% or 50\% of historical measurements independently and kept the forecast targets fixed. Figure~\ref{fig:thin} shows lower mean MSE for CISMix than for the reproduced APN at both rates on all four datasets. On PhysioNet, the absolute gap narrows from 0.0099 on intact histories to 0.0010 at 50\% removal. On MIMIC-III it remains 0.0357 at 50\%, although both models incur substantially higher error. These two rates describe moderate, independent loss of individual measurements. The companion score file includes the full sweep. Appendix~\ref{app:support} describes how we shared masks across models, and Table~\ref{tab:thin} gives the seed dispersion.

The five runs also reveal how often the average ordering holds. We paired runs by training seed and averaged over the three shared masks before comparing models. At 50\% removal, CISMix has lower MSE in all five pairs on HumanActivity and MIMIC-III, but in two of five on USHCN and PhysioNet. On PhysioNet, the sample standard deviation of the paired MSE differences is 0.0052, several times the mean gap. The small advantage in the average therefore masks substantial variation across fitted models.

\begin{figure}[!t]
\centering
\includegraphics[width=.9\columnwidth]{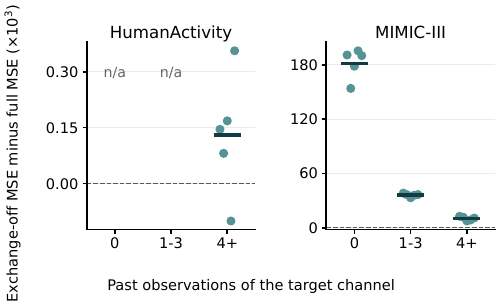}
\caption{Change in MSE when exchange is disabled. Points pair predictions from the same checkpoint and bars show five-seed means. Positive values favour exchange. The vertical scales differ. The label n/a (not applicable) marks groups with no test targets.}
\label{fig:group_effect}
\end{figure}

\paragraph{When does a channel benefit from its neighbours?}
For Figure~\ref{fig:group_effect}, we evaluated each checkpoint twice, first as trained and then with $\delta_{ck}^T=\mathbf 0$ and $\delta_c^D=\mathbf 0$. Both local paths remain active. We grouped targets by the number of past readings of their own channel. On MIMIC-III, exchange reduces MSE from 1.1394 to 0.9577 for the 1,724 targets with no such readings, a 15.9\% reduction. The reduction is 10.2\% for one to three readings and 2.8\% for four or more. On HumanActivity, all targets have at least four readings and the paired differences cluster near zero. Table~\ref{tab:history} gives group sizes and errors for all four benchmarks.

\paragraph{Does the direction of support matter?}
Within Trend Exchange, we replaced each $2\times2$ support matrix $R$ by $\tfrac12\operatorname{tr}(R)I_2$ at inference. This preserves average shrinkage while giving level and slope the same weight. The local fit stays fixed, but the new correction changes the coefficients $\theta_{ck}$ passed to the Trend Readout. Test MSE rises by 0.00255 on MIMIC-III and 0.00249 on PhysioNet. The change is small on HumanActivity ($+0.00003$) and favours the scalar weight on USHCN ($-0.00037$). Table~\ref{tab:direction} reports the paired differences across seeds.

\paragraph{Which targets account for the aggregate gain?}
Figure~\ref{fig:group_effect} measures the effect on an individual target group. To relate that effect to the benchmark metric, let $p_g$ be the fraction of observed test targets in group $g$ and let $\Delta_g$ be the mean MSE with both messages off minus the mean MSE with them enabled. Because test MSE weights each target equally, the aggregate reduction is exactly $\sum_g p_g\Delta_g$. Table~\ref{tab:decomposition} decomposes the mean MSE reduction on HumanActivity and MIMIC-III.
\begin{table}[!htb]\centering\small
\caption{Contribution of target groups to the reduction in MSE from enabling both exchanges, in units of $10^{-3}$ MSE. Shares count forecast targets. Only populated groups are listed; the $4+$ row is also the dataset total for HumanActivity.}
\label{tab:decomposition}
\begin{tabular}{llrrr}\toprule
Dataset & History & Share (\%) & $\Delta_g$ & $p_g\Delta_g$\\\midrule
HumanActivity & 4+ & 100.0 & +0.13 & +0.13\\
\midrule
MIMIC-III & 0 & 7.5 & +181.70 & +13.61\\
 & 1--3 & 51.2 & +36.12 & +18.48\\
 & 4+ & 41.3 & +10.27 & +4.25\\
 & All & 100.0 &  & +36.34\\
\bottomrule\end{tabular}\end{table}

On HumanActivity, all 5,910 test targets have at least four prior observations. Exchange reduces mean MSE from 0.04141 to 0.04128 and improves four of five checkpoints. The single populated group therefore accounts for the entire gain.

On MIMIC-III, targets with no own-channel history benefit most per target, but represent only 7.5\% of test observations. They contribute 0.0136 of the 0.0363 overall MSE reduction. Channels with one to three observations contribute 0.0185, or 51\% of the reduction. Together the two groups account for 88\% of the gain. The remaining 41.3\% of targets have at least four observations. Their mean improvement is 0.01027, compared with 0.00013 in the corresponding HumanActivity group. The same count threshold can thus select forecasts with very different sensitivity to other channels.

%\paragraph{Removing messages before or after training.}
%On MIMIC-III, MSE increases from 0.3838 to 0.4055 when CISMix is retrained without exchange (Table~\ref{tab:cismix_removal}) and to 0.4201 when both messages are suppressed only at inference (Table~\ref{tab:decomposition}). Retraining allows the remaining parameters to partially compensate for the absence of cross-channel information. Even after this adaptation, the model without exchange consistently exhibits higher MSE than Full CISMix across all five seeds.

\subsection{Carotid Plaque Forecasting}
\begin{table}[!htb]
\centering
\caption{Carotid plaque forecasting errors (mean $\pm$ sample standard deviation across five training seeds). Overall errors use standardised values. Plaque errors use mm$^2$ for MSE and mm for MAE. Bold and underlined means rank first and second.}
\label{tab:carotid}
\begingroup
\small
\setlength{\tabcolsep}{1.1pt}
\renewcommand{\arraystretch}{1.04}
\begin{tabular*}{\columnwidth}{@{\extracolsep{\fill}}lccc@{}}
\toprule
\textbf{MSE} $\downarrow$ & \textbf{Overall} & \textbf{Length} & \textbf{Width} \\
\midrule
Warpformer & \underline{0.4750}$\pm$0.0013 & \underline{13.0105}$\pm$0.0550 & \underline{0.3921}$\pm$0.0021 \\
tPatchGNN & 0.4808$\pm$0.0028 & 13.3238$\pm$0.0840 & 0.3979$\pm$0.0026 \\
APN & 0.4862$\pm$0.0002 & 13.5657$\pm$0.0317 & 0.4076$\pm$0.0007 \\
KAFNet & 0.4779$\pm$0.0022 & 13.4098$\pm$0.0899 & 0.3979$\pm$0.0032 \\
\textbf{CISMix} & \textbf{0.4707}$\pm$0.0007 & \textbf{12.9433}$\pm$0.0350 & \textbf{0.3884}$\pm$0.0007 \\
\midrule
\textbf{MAE} $\downarrow$ & \textbf{Overall} & \textbf{Length} & \textbf{Width} \\
\midrule
Warpformer & \underline{0.4572}$\pm$0.0007 & \underline{2.5037}$\pm$0.0028 & \underline{0.4020}$\pm$0.0016 \\
tPatchGNN & 0.4599$\pm$0.0011 & 2.5174$\pm$0.0194 & 0.4049$\pm$0.0022 \\
APN & 0.4630$\pm$0.0003 & 2.5486$\pm$0.0056 & 0.4117$\pm$0.0009 \\
KAFNet & 0.4582$\pm$0.0006 & 2.5371$\pm$0.0074 & 0.4056$\pm$0.0028 \\
\textbf{CISMix} & \textbf{0.4557}$\pm$0.0002 & \textbf{2.4932}$\pm$0.0049 & \textbf{0.4009}$\pm$0.0003 \\
\bottomrule
\end{tabular*}
\endgroup
\end{table}
We used earlier visits to forecast six cardiometabolic indicators and the dimensions of the longest reported carotid plaque at the final visit. We split 27,317 patients into disjoint training, validation, and test sets (Appendix~\ref{app:carotid}). Of 4,098 test patients, 3,819 had paired dimensions. CISMix achieved the lowest mean error on all six metrics (Table~\ref{tab:carotid}). Relative to Warpformer, overall MSE fell by 0.89\% (95\% paired bootstrap interval 0.36\% to 1.46\%). For length and width, the intervals for relative MSE reductions included zero. CISMix also achieves a $4.78\times$ inference speedup over Warpformer at the training batch size (Table~\ref{tab:carotid_cost}).

\section{Conclusion}
CISMix couples channel-independent temporal estimation with cross-channel correction. Each channel keeps a direct path to its forecast and uses the timing of its observations to weight the information it shares. Across four benchmarks, CISMix achieves the lowest reported MSE and MAE. On MIMIC-III, targets with fewer than four own-channel observations account for most of the gain from exchange at inference. On HumanActivity, where every target has at least four such observations, enabling exchange yields a small mean improvement.

\section*{AI Use Statement}
We used an artificial intelligence (AI) assistant, OpenAI Codex, to help revise the paper and improve the code. All AI-assisted outputs were reviewed and verified by the authors, who take full responsibility for the content of this paper.

\section*{Impact Statement}
A forecaster that can use other variables when a sensor falls silent could support monitoring in settings with intermittent measurements. In intensive care, however, the decision to measure a variable can itself reflect clinical concern or local practice. A forecast inferred from neighbouring channels could appear well supported even when the patient's condition has changed since the last measurement. For targets with no measurements of their own channel, exchange lowered error on MIMIC-III and raised it on PhysioNet (Table~\ref{tab:history}). A clinical evaluation should therefore report errors for unobserved channels separately, test transfer across monitoring protocols, and clearly distinguish forecasts from measurements in any display used for care.

% In the unusual situation where you want a paper to appear in the references without citing it in the main text, use \nocite

\bibliography{example_paper}
\bibliographystyle{icml2027}

%%%%%%%%%%%%%%%%%%%%%%%%%%%%%%%%%%%%%%%%%%%%%%%%%%%%%%%%%%%%%%%%%%%%%%%%%%%%%%%
%%%%%%%%%%%%%%%%%%%%%%%%%%%%%%%%%%%%%%%%%%%%%%%%%%%%%%%%%%%%%%%%%%%%%%%%%%%%%%%
% APPENDIX
%%%%%%%%%%%%%%%%%%%%%%%%%%%%%%%%%%%%%%%%%%%%%%%%%%%%%%%%%%%%%%%%%%%%%%%%%%%%%%%
%%%%%%%%%%%%%%%%%%%%%%%%%%%%%%%%%%%%%%%%%%%%%%%%%%%%%%%%%%%%%%%%%%%%%%%%%%%%%%%
\newpage
\appendix
\onecolumn
\section{CISMix: Feature Definitions and Computational Details}
\label{app:cismix_details}

\subsection{Channel-Independent Encoding: Exact Definitions}
\paragraph{History Metadata and Empty Channels.}
For channel $c$, let $n_c=\sum_i m_{ic}$,
$\bar x_c=\sum_i m_{ic}x_{ic}/\max(n_c,1)$, and
$\mathrm{age}_c=(t_0-t_c^{\mathrm{last}})/\Delta$.
If $n_c=0$, the mean, latest value, and branch anchors are set to zero and the age to one. The two branch anchors have independent trainable coefficients. Their metadata vectors are
\begin{equation}
\begin{aligned}
\zeta_c^T={}&[a_c^T,\bar x_c-a_c^T,x_c^{\mathrm{last}}-a_c^T,
\mathrm{age}_c,\log(1+n_c)/5,\mathbf1(n_c>0)],\\
\zeta_c^D={}&[a_c^D,x_c^{\mathrm{last}}-a_c^D,\bar x_c-a_c^D,
\mathrm{age}_c,\log(1+n_c)/5].
\end{aligned}
\end{equation}
An unobserved channel has zero outgoing trend and detail messages. Its prediction can draw on incoming messages and the learned readout.

\paragraph{Multiscale Trend Encoding: Support Descriptors.}
For $u_{ik}=(1+\lambda_k)\tau_i$, define
$g_{a,ck}=\sum_i m_{ic}w_{ik}u_{ik}^{a}$ for $a=0,1,2$,
$w_{2,ck}=\sum_i m_{ic}w_{ik}^2$, and the weighted residual sum of squares (RSS) as
\begin{equation}
\mathrm{RSS}_{ck}
=\sum_i m_{ic}w_{ik}
\big(x_{ic}-a_c^T-\beta_{ck,0}-u_{ik}\beta_{ck,1}\big)^2.
\end{equation}
We compute the RSS from weighted moments and round negative values caused by floating-point error up to zero. With $\epsilon=10^{-6}$, the three scalar descriptors are
\begin{equation}
\begin{aligned}
\rho_{ck}&=\log\!\left(1+\frac{\mathrm{RSS}_{ck}}{\max(g_{0,ck},\epsilon)}\right),\\
n_{ck}^{\mathrm{eff}}&=\frac{g_{0,ck}^2}{\max(w_{2,ck},\epsilon)},\qquad
s_{ck}^{\mathrm{eff}}=\frac{\log(1+n_{ck}^{\mathrm{eff}})}5,\\
v_{ck}^{t}&=\log\!\left(1+\max\!\left[
\frac{g_{2,ck}}{\max(g_{0,ck},\epsilon)}
-\left(\frac{g_{1,ck}}{\max(g_{0,ck},\epsilon)}\right)^2,0
\right]\right).
\end{aligned}
\end{equation}
Thus
$\xi_{ck}=[\rho_{ck},s_{ck}^{\mathrm{eff}},v_{ck}^{t},R_{ck,00},R_{ck,11}]^\top$.

\paragraph{Time-Basis and Ridge Parameterizations.}
Trend rates are
$\lambda_k=\exp(\operatorname{clip}(\ell_k^\lambda,-7,7))$,
and their weights are
$w_{ik}=\exp(\operatorname{clip}(\lambda_k\tau_i,-80,0))$.
Ridge strengths are
$\eta_{ck}=\eta_0\exp(\operatorname{clip}(\ell_{ck}^{\eta},-5,5))+10^{-5}$
where $\eta_0>0$ is a fixed hyperparameter specified in Appendix~\ref{app:cismix_experiments}.
For $H=G+\eta I_2$, the closed-form inverse uses
$\max(H_{00}H_{11}-H_{01}^2,10^{-10})$ as its denominator.

For the Detail Branch, fixed reference centers $\mu_k^0$ are equally spaced on $[-1,0]$, and
\begin{equation}
\mu_k=\mu_k^0+\frac{\tanh(\delta_k)}{K_D},\qquad
s_k=\exp(\operatorname{clip}(\ell_k^s,-7,1)).
\end{equation}
The kernel weight is implemented as
$\exp(\max[-z_{ik}^2/2,-80])$.
The centers and widths are shared across channels.

\subsection{Support-Aware Channel Mixing: Operator Properties}
\label{app:operators}
\paragraph{Interpretation of Observation Support.}
For $G\succeq0$ and $\eta>0$, write $G=V\operatorname{diag}(g_1,g_2)V^\top$. Then
\begin{equation}
R=V\operatorname{diag}\!\left(\frac{\eta}{g_1+\eta},\frac{\eta}{g_2+\eta}\right)V^\top,
\qquad
I_2-R=G(G+\eta I_2)^{-1}.
\end{equation}
Thus $0\prec R\preceq I_2$ and $0\preceq I_2-R\prec I_2$. At fixed $\eta$, a larger design eigenvalue increases the sender weight and decreases the recipient weight along the same eigenvector. For an unobserved channel, the centered coefficients and anchor are zero, and $R=I_2$. Its outgoing state vanishes.

\paragraph{Detail Exchange: Factorized Implementation.}
Let $H\in\mathbb R^{C\times h}$ have rows
$\bar\kappa_c h_c^{D,0}$ and let $S,U\in\mathbb R^{C\times r}$ be the detail sender and receiver matrices. The detail messages take the form
\begin{equation}
M_D=U(S^\top H)-\operatorname{diag}\big(\operatorname{diag}(US^\top)\big)H.
\end{equation}
Row $c$ gives $m_c^D$ in Eq.~\eqref{eq:cismix_detail_exchange}. Rowwise dot products of $U$ and $S$ remove self-contributions without forming a $C\times C$ matrix. The local path retains $h_c^{D,0}$.

\subsection{Query-Conditioned Forecasting: Exact Trend Readout}
\label{app:readout}
Write $\chi_{ck}=[\rho_{ck},s_{ck}^{\mathrm{eff}},v_{ck}^{t}]$.
The local feature vector at query $q$ is
\begin{equation}
z_c^T(q)=\operatorname{concat}\!\left(
\{\theta_{ck}\}_k,
\{R_{ck,00},R_{ck,01},R_{ck,11}\}_k,
\{\chi_{ck}\}_k,
\{\theta_{ck,0},d_{ck}(q)\theta_{ck,1}\}_k,
\zeta_c^T
\right)\in\mathbb R^{10K_T+6}.
\end{equation}
We stack corrected level and slope by scale and concatenate the remaining scalar features across scales. With a learned channel coordinate $e_c\in\mathbb R^2$,
\begin{equation}
\begin{aligned}
H_c^T(q)&=\operatorname{SiLU}\!\left(
W_T z_c^T(q)+b_T+
U_T[q,q^2,\log(1+q_+)]^\top+A_Te_c
\right),\\
f_c^T(q)&=(w_T+w_{T,c})^\top H_c^T(q).
\end{aligned}
\end{equation}
$W_T\in\mathbb R^{h\times(10K_T+6)}$,
$U_T\in\mathbb R^{h\times3}$,
$A_T\in\mathbb R^{h\times2}$, and
$w_T,w_{T,c}\in\mathbb R^h$.
Each scale's corrected coefficients and support descriptors remain separate inputs to this readout.

\subsection{Parameter Count and Memory Cost}
\paragraph{Parameter Count.}
For $k=K_T$ and $d=K_D$, the numbers of trainable parameters in the Trend Branch, Detail Branch, and fusion are
\begin{equation}
\begin{aligned}
P_T&=k(1+5C+10h+4Cr)+Ch+4C+13h+8r^2+5,\\
P_D&=d(2+3C+4h)+C+2Ch+12h+2Cr+h^2+4,\\
P_F&=C.
\end{aligned}
\end{equation}
Their sum is
\begin{equation}
P=k(1+5C+10h+4Cr)+d(2+3C+4h)
+3Ch+6C+25h+8r^2+2Cr+h^2+9.
\end{equation}
The numerical parameter counts and initialization settings for each dataset are provided in Appendix~\ref{app:cismix_experiments}.

\paragraph{Memory and Batching.}
A conservative memory bound for parameters and one batch's main inputs, outputs, and activations is
\begin{equation}
O\!\left(P+B\left[
TC+T(k+d)+C(k+d+h+r)+rh+QC(k+h)
\right]\right).
\end{equation}
Gradients and Adam states add $O(P)$ storage. The temporal kernels have shapes $B\times T\times k$ and $B\times T\times d$. Dense batched matrix products perform the weighted reductions.

\section{Additional Experimental Details}
\label{app:cismix_experiments}
\subsection{Datasets and Forecasting Windows}
\label{app:cismix_data}
Table~\ref{tab:cismix_data} counts forecast windows in each split. HumanActivity uses 3 seconds of history to forecast the next 0.3 seconds. USHCN uses a history of 150 timestamp units and MIMIC-III uses 36 hours (72 half-hour units). Both predict the next three recorded timestamps. Each window in the repaired PhysioNet benchmark contains up to 36 historical timestamps and three target timestamps.

\begin{table}[ht]
\centering
\caption{Channels and forecast windows by dataset.}
\label{tab:cismix_data}
\small
\begin{tabular}{lrrrr}
\toprule
Dataset & Channels & Training & Validation & Test\\
\midrule
HumanActivity & 12 & 949 & 193 & 218\\
USHCN & 5 & 901 & 101 & 112\\
PhysioNet & 36 & 9,703 & 1,079 & 1,199\\
MIMIC-III & 96 & 17,212 & 1,913 & 2,125\\
\bottomrule
\end{tabular}
\end{table}

\subsection{Selected Configurations and Initialization}
Table~\ref{tab:cismix_config} gives the dimensions of both branches and their shared interaction width $r$. Table~\ref{tab:cismix_training} lists the loss weights, learning rates, and batch sizes.
\begin{table}[ht]\centering
\begin{minipage}[t]{.50\linewidth}
\centering
\caption{Selected CISMix dimensions and parameter counts.}
\label{tab:cismix_config}
\small\setlength{\tabcolsep}{3pt}
\begin{tabular}{lrrrrrr}
\toprule
Dataset & $C$ & $K_T$ & $K_D$ & $h$ & $r$ & Parameters\\
\midrule
HumanActivity & 12 & 8 & 8 & 8 & 3 & 3,617\\
USHCN & 5 & 12 & 12 & 12 & 5 & 4,645\\
PhysioNet & 36 & 8 & 8 & 16 & 5 & 13,049\\
MIMIC-III & 96 & 4 & 8 & 24 & 4 & 21,685\\
\bottomrule
\end{tabular}
\end{minipage}\hfill
\begin{minipage}[t]{.48\linewidth}
\centering
\caption{Initial learning rate ($\mathrm{lr}_0$), loss weight, and batch sizes ($B$).}
\label{tab:cismix_training}
\small\setlength{\tabcolsep}{3pt}
\begin{tabular}{lrrrr}
\toprule
Dataset & $\mathrm{lr}_0$ & $\lambda_{\rm MAE}$ & Train $B$ & Evaluation $B$\\
\midrule
HumanActivity & 0.01 & 1.0 & 16 & 16\\
USHCN & 0.001 & 0.5 & 32 & 32\\
PhysioNet & 0.01 & 0.5 & 32 & 32\\
MIMIC-III & 0.003 & 0.5 & 16 & 32\\
\bottomrule
\end{tabular}
\end{minipage}
\end{table}

We initialize the $K_T$ learnable trend rates on a logarithmic grid from $0.1$ to $\Lambda_{\rm init}$ and space the trend scale logits evenly over $[-b_{\rm recent},b_{\rm recent}]$.
\begin{table}[ht]
\centering
\caption{Initialization of selected configurations. $\gamma^T,\gamma^D$ are anchor logits; $\pi_{\rm init}$ is the initial trend weight in fusion.}
\label{tab:cismix_initialization}
\small
\begin{tabular}{lrrrrr}
\toprule
Dataset & $\Lambda_{\rm init}$ & $b_{\rm recent}$ & $\gamma^T$ & $\gamma^D$ & $\pi_{\rm init}$\\
\midrule
HumanActivity & 64 & 0 & 1 & 0 & 0.50\\
USHCN & 256 & 2 & 3 & 3 & 0.75\\
PhysioNet & 64 & 0 & 1 & 0 & 0.50\\
MIMIC-III & 256 & 2 & 3 & 3 & 0.75\\
\bottomrule
\end{tabular}
\end{table}

Across datasets, we set $\eta_0=1$ and initialize the log-ridge parameters to zero, $\upsilon_{ck}=0.25$, and $\nu_{ck}=0$. The Trend Exchange gate starts with logits of $-2$ and zero descriptor weights. Detail kernels start at their reference centres with width $1.5/K_D$. The Detail Exchange gate starts with zero weights and a bias of $-2$. We initialize the fusion logit to $\log[\pi_{\rm init}/(1-\pi_{\rm init})]$. Zero initial output weights, detail quadratic coefficients, and trend output biases give the Trend Branch its affine forecast and the Detail Branch its anchor at initialisation. Detail dropout is zero.

\subsection{Training, Evaluation, and Configuration Selection}
We use Adam~\citep{kingma2015adam} with zero weight decay and no gradient clipping. At epoch $e$ (counting from one), the learning rate is $\mathrm{lr}_0\,0.8^{\max(0,e-3)}$. We tune the training batch size and fix the evaluation batch size for each dataset. On MIMIC-III, each optimiser update uses 16 samples, while validation and testing use batches of 32. For early stopping, we shuffle the validation set, drop the last incomplete batch, and average the masked MSE of the full batches. A tie retains the later checkpoint and resets patience. For final validation and testing, we restore the selected checkpoint and include the last partial batch. We divide the sums of squared and absolute errors by the total number of observed targets.

For HumanActivity and MIMIC-III, we combined the values with the lowest five-seed mean validation MSE in the initial one-coordinate sweeps. For USHCN and PhysioNet, we cycled through the six grids in Table~\ref{tab:cismix_grid}, updating a coordinate whenever its new value lowered mean validation MSE. The search stopped when a full cycle yielded no improvement.

\subsection{Component Removal Protocol}
\label{app:removal}

Full CISMix in Table~\ref{tab:cismix_removal} uses the same 20 checkpoints as in Table~\ref{tab:cismix_accuracy}. For each dataset, all ablated variants inherit the architecture and training hyperparameters reported in Tables~\ref{tab:cismix_config}--\ref{tab:cismix_initialization}.

For each training seed (2024--2028), we first initialise the full architecture and then remove the designated components before constructing the optimiser. This procedure preserves the initial values of all retained parameters and the order of training and validation batches across variants. We use identical data splits, loss functions, learning rate schedules, batch sizes, and early stopping criteria. Each variant is trained from scratch for up to 200 epochs with a patience of ten epochs. We select the checkpoint with the lowest validation MSE for testing.

\paragraph{No exchange.}
We remove Trend Exchange and Detail Exchange, including their associated gates, while retaining both channel-independent encoders, their readouts, and Channelwise Fusion.

\paragraph{No Trend Branch.}
We remove the entire Trend Branch and Channelwise Fusion. The Detail Branch retains its encoding, exchange, and readout modules and directly produces the final forecast.

\paragraph{No Detail Branch.}
We remove the entire Detail Branch and Channelwise Fusion. The Trend Branch retains its encoding, exchange, and readout modules and directly produces the final forecast.

All results are reported as the mean and sample standard deviation over five training seeds. Relative changes are computed from the unrounded mean errors of each variant and Full CISMix.

\subsection{Sensitivity Grids}
\begin{table}[ht]\centering
\caption{Values tested for each hyperparameter.}
\label{tab:cismix_grid}
\small
\begin{tabular}{ll}
\toprule
Coordinate & Values\\
\midrule
$K_T$ & $2,4,6,8,12$\\
$K_D$ & $4,8,12,16,24$\\
$h$ & $4,8,12,16,24$\\
$r$ & $1,2,3,4,5$\\
Training batch size & $8,16,32,64,128$\\
Initial learning rate & $0.0003,0.001,0.003,0.01,0.03$\\
\bottomrule
\end{tabular}
\end{table}

The six sweeps share one central configuration, giving 25 configurations per dataset and five seeds per configuration. Changing $K_D$ also changes the initial kernel width ($1.5/K_D$) and the maximum centre offset ($1/K_D$).
\section{Computational Efficiency Measurements}
\label{app:radar}
For each dataset, we profiled all five models on the same three validation batches of four samples, starting at the first, middle, and fourth-from-last indices. We used the forecasting windows and observation masks of the accuracy experiments, including the repaired PhysioNet split. Table~\ref{tab:effraw} reports the cost for each model and dataset.

\paragraph{Model configurations.}
CISMix uses the dimensions in Table~\ref{tab:cismix_config}, and APN uses its dataset-specific reproduction settings. For KAFNet~\citep{zhou2026kafnet}, we applied the released HumanActivity configuration to all four datasets ($K=4$, hidden width 16, pre-convolution width 32, time embedding width 10, one head, one layer). tPatchGNN~\citep{zhang2024tpatchgnn} uses its released forecasting module with hidden widths 32, 32, 64, and 64 in the dataset order of Table~\ref{tab:cismix_config}. We partitioned each history into 10, 12, 3, and 3 equal-duration, nonoverlapping patches, respectively. For Warpformer~\citep{zhang2023warpformer}, we paired its attention and encoder layers with the APN benchmark's forecasting adapter and warping grid. Width, head count, and depth were $(256,4,2)$ on MIMIC-III and $(64,1,3)$ elsewhere. These model configurations are primarily used to compare computational efficiency.

\paragraph{Timing and memory.}

\begin{figure}[t]
\centering
\includegraphics[width=.6\columnwidth]{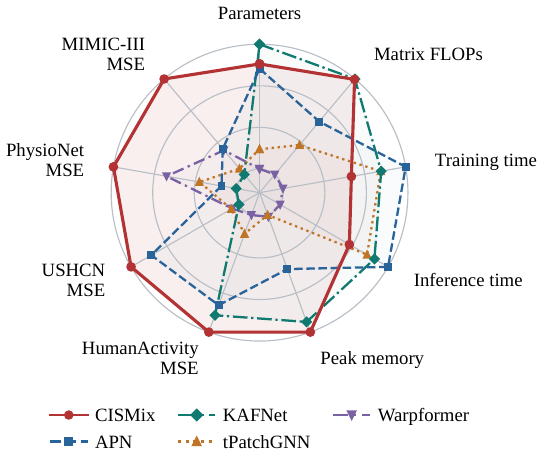}
\caption{MSE by dataset and computational costs averaged across datasets. Larger radii indicate lower values on logarithmic axes. Times are in ms per batch of four, FLOPs cover matrix products and convolutions, and memory is the additional peak inference allocation in MiB. See Tables~\ref{tab:cismix_accuracy} and~\ref{tab:effraw}.}
\label{fig:effradar}
\end{figure}

Each model and dataset ran in a separate process on one NVIDIA GeForce RTX 3090 using eager execution and 32-bit floating-point arithmetic with TensorFloat-32 disabled. Timing began after model construction, input packing, and transfer to the graphics processing unit (GPU). For each batch and mode, we ran three warm-ups and timed three synchronised intervals of five calls. We report the median of the nine interval means per dataset. Inference used evaluation mode with gradients disabled. A training step from randomly initialised weights comprised a forward pass, masked MSE, backpropagation, and an Adam update.

Peak inference memory measures additional allocated GPU memory above the resident inputs and model. Forward FLOPs count matrix products and convolutions recorded by the PyTorch profiler. We averaged memory and FLOP counts over the three batches. Each cost axis in Figure~\ref{fig:effradar} gives equal weight to the four datasets. Its logarithmic scale maps the smallest cost to radius 1 and the largest to 0.16.
\begin{table}[!htb]\centering\small\setlength{\tabcolsep}{3pt}
\caption{Computational costs per batch of four samples on an RTX 3090. Parameters (Params) count trainable weights. Millions of floating-point operations (MFLOPs) cover matrix products and convolutions. Train and Infer give milliseconds per batch. Memory is the extra peak inference allocation in mebibytes (MiB).}
\label{tab:effraw}
\begin{tabular}{lrrrrrrrrrr}\toprule
 & \multicolumn{5}{c}{HumanActivity} & \multicolumn{5}{c}{USHCN}\\
\cmidrule(lr){2-6}\cmidrule(lr){7-11}
Model & Params & MFLOPs & Train & Infer & MiB & Params & MFLOPs & Train & Infer & MiB\\\midrule
CISMix & 3,617 & 1.64 & 7.847 & 2.110 & 1.314 & 4,645 & 1.69 & 7.703 & 2.130 & 1.164\\
APN & 28,789 & 411.92 & 2.594 & 0.837 & 27.598 & 1,970 & 37.86 & 2.399 & 0.574 & 7.694\\
KAFNet & 5,135 & 1.58 & 4.177 & 1.009 & 1.460 & 5,135 & 0.61 & 4.155 & 1.016 & 1.374\\
tPatchGNN & 165,634 & 258.12 & 3.763 & 0.928 & 34.378 & 167,542 & 232.50 & 3.757 & 0.907 & 46.207\\
Warpformer & 181,495 & 1,226.54 & 23.338 & 11.329 & 17.202 & 179,624 & 1,682.08 & 34.386 & 22.351 & 26.388\\
\midrule
 & \multicolumn{5}{c}{PhysioNet} & \multicolumn{5}{c}{MIMIC-III}\\
\cmidrule(lr){2-6}\cmidrule(lr){7-11}
Model & Params & MFLOPs & Train & Infer & MiB & Params & MFLOPs & Train & Infer & MiB\\\midrule
CISMix & 13,049 & 2.57 & 7.792 & 2.131 & 1.350 & 21,685 & 7.47 & 7.784 & 2.147 & 1.555\\
APN & 6,701 & 18.12 & 2.430 & 0.574 & 3.486 & 13,777 & 101.35 & 2.497 & 0.737 & 24.250\\
KAFNet & 5,135 & 2.73 & 4.076 & 1.024 & 1.479 & 5,135 & 7.94 & 4.214 & 1.020 & 3.691\\
tPatchGNN & 362,178 & 763.59 & 3.772 & 0.897 & 71.367 & 363,378 & 3,345.61 & 5.473 & 2.322 & 370.085\\
Warpformer & 185,607 & 1,317.58 & 19.492 & 7.762 & 17.424 & 1,667,331 & 59,122.74 & 54.310 & 24.097 & 423.682\\
\bottomrule\end{tabular}\end{table}

\section{Forecasting with Limited Observation Support}
\label{app:support}
We evaluated the five selected CISMix checkpoints and five reproduced APN checkpoints per dataset on the same test windows. The zero-removal APN scores in Table~\ref{tab:thin} come from these runs. The corresponding APN scores in Table~\ref{tab:cismix_accuracy} come from the reference comparison. For each mask draw we sampled a uniform random number for every historical entry and removed an observed entry whenever its draw fell below the removal rate. The masks are nested across rates and shared across models and training seeds. We computed each score over all observed forecast targets, averaged the three mask draws within a training seed, then summarised the five seed means.

For the direction experiment, we replaced $R_{ck}$ by its trace-matched scalar counterpart only in the sender and receiver operators of Trend Exchange. The local fits, original support descriptors, detail forecasts, and learned weights stayed fixed. We recomputed $\delta_{ck}^T$ and passed the updated $\theta_{ck}$ through the Trend Readout. For the history-count experiment, we set both corrections to zero at inference. The readouts then used $\tilde\beta_{ck}$ and $h_c^{D,0}$, and the quadratic path still used $v_c$. HumanActivity and USHCN have at least four historical observations of the target channel for every test target. PhysioNet and MIMIC-III populate all three groups.

\begin{table}[!htb]\centering\small
\caption{Test MSE under independent removal of history observations. Each entry gives the mean $\pm$ sample standard deviation over five training seeds after averaging over mask draws.}
\label{tab:thin}
\begin{tabular}{llrrr}\toprule
Dataset & Model & 0\% & 25\% & 50\%\\\midrule
HumanActivity & CISMix & $0.0413\pm0.0005$ & $0.0436\pm0.0003$ & $0.0486\pm0.0005$\\
 & APN & $0.0421\pm0.0001$ & $0.0447\pm0.0001$ & $0.0499\pm0.0001$\\
USHCN & CISMix & $0.1523\pm0.0026$ & $0.1549\pm0.0021$ & $0.1602\pm0.0028$\\
 & APN & $0.1591\pm0.0138$ & $0.1613\pm0.0143$ & $0.1681\pm0.0161$\\
PhysioNet & CISMix & $0.2832\pm0.0005$ & $0.3059\pm0.0028$ & $0.3434\pm0.0055$\\
 & APN & $0.2931\pm0.0009$ & $0.3110\pm0.0008$ & $0.3444\pm0.0008$\\
MIMIC-III & CISMix & $0.3838\pm0.0030$ & $0.4262\pm0.0047$ & $0.5090\pm0.0045$\\
 & APN & $0.4305\pm0.0040$ & $0.4688\pm0.0045$ & $0.5447\pm0.0059$\\
\bottomrule\end{tabular}\end{table}

\begin{table}[!htb]\centering\small
\caption{Changing Trend Exchange at inference. The scalar-support column gives paired changes in test MSE ($\times 10^3$, mean $\pm$ sample standard deviation over five seeds). Positive values indicate higher error than intact CISMix.}
\label{tab:direction}
\begin{tabular}{lrr}\toprule
Dataset & Full MSE & Scalar support\\\midrule
HumanActivity & 0.04128 & $0.03\pm0.10$\\
USHCN & 0.15232 & $-0.37\pm0.26$\\
PhysioNet & 0.28317 & $2.49\pm2.43$\\
MIMIC-III & 0.38380 & $2.55\pm2.05$\\
\bottomrule\end{tabular}\end{table}

\begin{table}[!htb]\centering\small
\caption{Test MSE by the number of historical observations of the target channel (mean $\pm$ sample standard deviation over five seeds). Each observed forecast target belongs to one group. Exchanges off suppresses both messages at inference in the same fitted CISMix.}
\label{tab:history}
\begin{tabular}{llrrrr}\toprule
Dataset & History count & Targets & CISMix & Exchanges off & APN\\\midrule
HumanActivity & 4+ & 5,910 & $0.0413\pm0.0005$ & $0.0414\pm0.0005$ & $0.0421\pm0.0001$\\
USHCN & 4+ & 368 & $0.1523\pm0.0026$ & $0.1505\pm0.0022$ & $0.1591\pm0.0138$\\
PhysioNet & 0 & 285 & $0.9049\pm0.0753$ & $0.8840\pm0.0160$ & $0.9262\pm0.0025$\\
PhysioNet & 1--3 & 2,557 & $0.2554\pm0.0039$ & $0.2662\pm0.0036$ & $0.2760\pm0.0012$\\
PhysioNet & 4+ & 24,166 & $0.2788\pm0.0002$ & $0.2809\pm0.0007$ & $0.2874\pm0.0010$\\
MIMIC-III & 0 & 1,724 & $0.9577\pm0.0217$ & $1.1394\pm0.0107$ & $1.1495\pm0.0177$\\
MIMIC-III & 1--3 & 11,777 & $0.3165\pm0.0011$ & $0.3526\pm0.0022$ & $0.3604\pm0.0031$\\
MIMIC-III & 4+ & 9,514 & $0.3631\pm0.0042$ & $0.3734\pm0.0032$ & $0.3871\pm0.0060$\\
\bottomrule\end{tabular}\end{table}

\section{Experiment Details of Carotid Plaque Forecasting}
\label{app:carotid}

\paragraph{Cohort and outcome.}
We linked health examinations from 2020 through 2025 using a coded patient identifier and ordered visits by examination date. Of 69,629 people with at least two distinct visits, 27,345 had at least one carotid ultrasound report with an explicit pair of dimensions. We excluded three inconsistent demographic histories, eight patients with no observed input, and 17 with no observed target at the final visit. The remaining 27,317 patients contributed 90,646 visits. The median interval between the last two visits was 373 days (interquartile range 353--474 days).

We parsed positive length--width pairs with explicit units from the carotid portion of the report. We excluded isolated thickness readings, three-dimensional measurements, and pairs attributed to other structures. We treated the first and second values as length and width. For multiple pairs, we retained the largest reported length and its paired width, breaking length ties by width. The measurements describe the selected plaque at each examination. The reports do not establish lesion identity across visits. Eligibility depends on documentation at any visit, including the final one, so this retrospective sample cannot estimate plaque incidence in an unselected population.

\paragraph{Prediction protocol.}
We randomly split patients into 19,121 for training, 4,098 for validation, and 4,098 for testing, using split seed 2024. Each patient contributed one prediction at the final visit. Inputs consisted of earlier measurements, their observation masks and times, and the requested forecast time. The eight channels were triglycerides, total cholesterol, high- and low-density lipoprotein cholesterol, systolic blood pressure, fasting blood glucose, and the two plaque dimensions. We centred time at the preceding visit and mapped a day offset $d$ to $0.5+d/4392$. We standardised each channel using observed training histories alone. The five models shared the same input tensors, observed targets, patient partitions, and per-seed batch order. Warpformer used the fixed-step forecasting head from the benchmark adapter.

\paragraph{Training and evaluation.}
For this study, all methods minimised masked MSE using Adam, batch size 256, and an initial learning rate of 0.003. After three epochs, we multiplied the rate by 0.8 per epoch. We clipped the gradient norm at one and selected the lowest full-validation MSE over at most 200 epochs with patience ten. For each metric we report the mean and sample standard deviation across five training seeds (2024--2028), holding the patient split fixed. We compute both statistics before rounding. Overall errors weight each of the 31,737 observed standardised targets equally. We converted predictions of length and width back to millimetres and evaluated them on the same 3,819 patients with a final pair. Of these, 3,261 had an earlier pair, and 558 had their first documented pair at the final visit. Missing dimensions contributed no loss. The 279 remaining test patients contributed only their observed clinical indicators.

\paragraph{Uncertainty and repeated measurements.}
We averaged each patient's loss contributions across seeds and resampled 4,098 test patients with replacement 5,000 times, pairing all models within each draw. We computed relative reductions from unrounded errors. Against Warpformer, the overall MSE reduction was 0.89\% (95\% percentile interval 0.36\% to 1.46\%). For length and width the reductions were 0.52\% ($-0.82$\% to 1.87\%) and 0.95\% ($-0.22$\% to 2.17\%), respectively. These intervals quantify variation across test patients conditional on the fitted models and the split. The standard deviations in Table~\ref{tab:carotid} quantify variation across training seeds. Among patients with both earlier and final measurements, CISMix achieved length and width MAEs of $2.5175\pm0.0046$~mm and $0.4062\pm0.0004$~mm. Carrying the last recorded pair forward yielded 2.8873~mm and 0.4670~mm.

\paragraph{Computational efficiency on the hospital cohort.}
Warpformer was the strongest baseline on all six metrics in Table~\ref{tab:carotid}. CISMix used 87.86\% fewer trainable parameters (Table~\ref{tab:carotid_cost}). At 256 patients per batch, CISMix required 97.56\% fewer profiled operations per forward pass. Training steps were
$3.85\times$ faster and inference was $4.78\times$ faster. At batch size four, the speedups were $1.50\times$ and $2.08\times$, respectively.

We ran both models on a single thread of an Intel Core i5-10500 processor using PyTorch 2.5.1 in single precision. We timed full Adam steps on three preloaded training batches and inference with the selected checkpoints on three preloaded validation batches. After three warm-ups per batch, we timed three groups of five calls and retained the median of the nine group means per seed.

\begin{table}[!htb]
\centering
\caption{Computational costs for carotid plaque forecasting. Times in milliseconds per batch are means $\pm$ sample standard deviations over five seeds. MFLOPs cover matrix products and convolutions during inference.}
\label{tab:carotid_cost}
\small
\setlength{\tabcolsep}{5pt}
\renewcommand{\arraystretch}{1.05}
\begin{tabular}{@{}rlrrrr@{}}
\toprule
Batch & Model & Parameters & MFLOPs & Training step & Inference \\
\midrule
4 & CISMix & 1,781 & 0.0790 & $12.3851\pm1.1349$ & $3.0536\pm0.1997$ \\
4 & Warpformer & 14,665 & 3.2317 & $18.5819\pm0.5328$ & $6.3450\pm0.5738$ \\
\midrule
256 & CISMix & 1,781 & 5.0383 & $25.1689\pm0.6789$ & $8.4929\pm0.4184$ \\
256 & Warpformer & 14,665 & 206.8275 & $96.7817\pm5.3103$ & $40.6218\pm1.3117$ \\
\bottomrule
\end{tabular}
\end{table}

%%%%%%%%%%%%%%%%%%%%%%%%%%%%%%%%%%%%%%%%%%%%%%%%%%%%%%%%%%%%%%%%%%%%%%%%%%%%%%%
%%%%%%%%%%%%%%%%%%%%%%%%%%%%%%%%%%%%%%%%%%%%%%%%%%%%%%%%%%%%%%%%%%%%%%%%%%%%%%%

\end{document}